\documentclass[11pt]{article}

\usepackage[final]{acl}

\usepackage{times}
\usepackage{latexsym}

\usepackage[T1]{fontenc}

\usepackage[utf8]{inputenc}

\usepackage{microtype}

\usepackage{inconsolata}

\usepackage{graphicx}
\usepackage{newfloat}
\usepackage{listings}

\usepackage{booktabs}
\usepackage{algorithm}
\usepackage{amsmath}
\usepackage{amssymb}
\usepackage{cuted}
\usepackage{multirow}
\usepackage{algorithmic}

\title{Are Debate Topics Inherently Fair? Formalization, Empirical Analysis, and LLM-based Quantification of Topic Fairness Bias}

\author{
  \textbf{Xiaoyong Huang\textsuperscript{1}\thanks{\;Equal contribution.}},
  \textbf{Guanlan Yue\textsuperscript{1}\footnotemark[1]},
  \textbf{Hao Wang\textsuperscript{2}}
  \\
  \textbf{Heli Sun\textsuperscript{1,2}\thanks{\;Corresponding authors.}},
  \textbf{Zejun Wang\textsuperscript{1}},
\textbf{Yuting Huang\textsuperscript{1}\footnotemark[1]},
  \textbf{Jiaruo Wu\textsuperscript{2}},
  \textbf{Liang He\textsuperscript{1}}
  \\[0.5ex]
  \textsuperscript{1}Faculty of Electronic and Information Engineering, Xi'an Jiaotong University
  \\
  \textsuperscript{2}School of Journalism and New Media, Xi'an Jiaotong University
  \\
  \small{
    \textbf{Correspondence:} \href{mailto:hxy\_computer@stu.xjtu.edu.cn}{hxy\_computer@stu.xjtu.edu.cn}
  }
  }

\begin{document}
\maketitle
\begin{abstract}
Debate topic fairness is a foundational yet under-explored issue in competitive argumentation: imbalanced topics grant one side structural advantages, causing outcomes to reflect inherent bias rather than debater capability. Despite its practical importance, existing work lacks formal definitions and ex-ante assessment methods. This paper addresses this gap through three contributions. First, we formally define \textit{fairness deviation} as the departure of expected win probability from 50\% under equal-skill conditions, distinguishing structural bias from legitimate design asymmetry. Second, applying hierarchical modeling to tournament data, we find that while most topics are structurally balanced, a non-trivial subset exhibits severe intrinsic asymmetry in argumentation conditions. Third, to enable prospective screening beyond retrospective analysis, we propose Adversarial Debate Topic Simulation (ADTS), an LLM-based framework that estimates fairness deviation via simulated debates. Experiments demonstrate that ADTS reliably captures structural bias. This work establishes topic fairness as a foundational evaluation dimension and provides organizers with a diagnostic tool to screen biased topics pre-deployment. Code is available in the supplementary materials.
\end{abstract}

\section{Introduction}

\begin{figure}[t]
\centering
\includegraphics[width=\columnwidth]{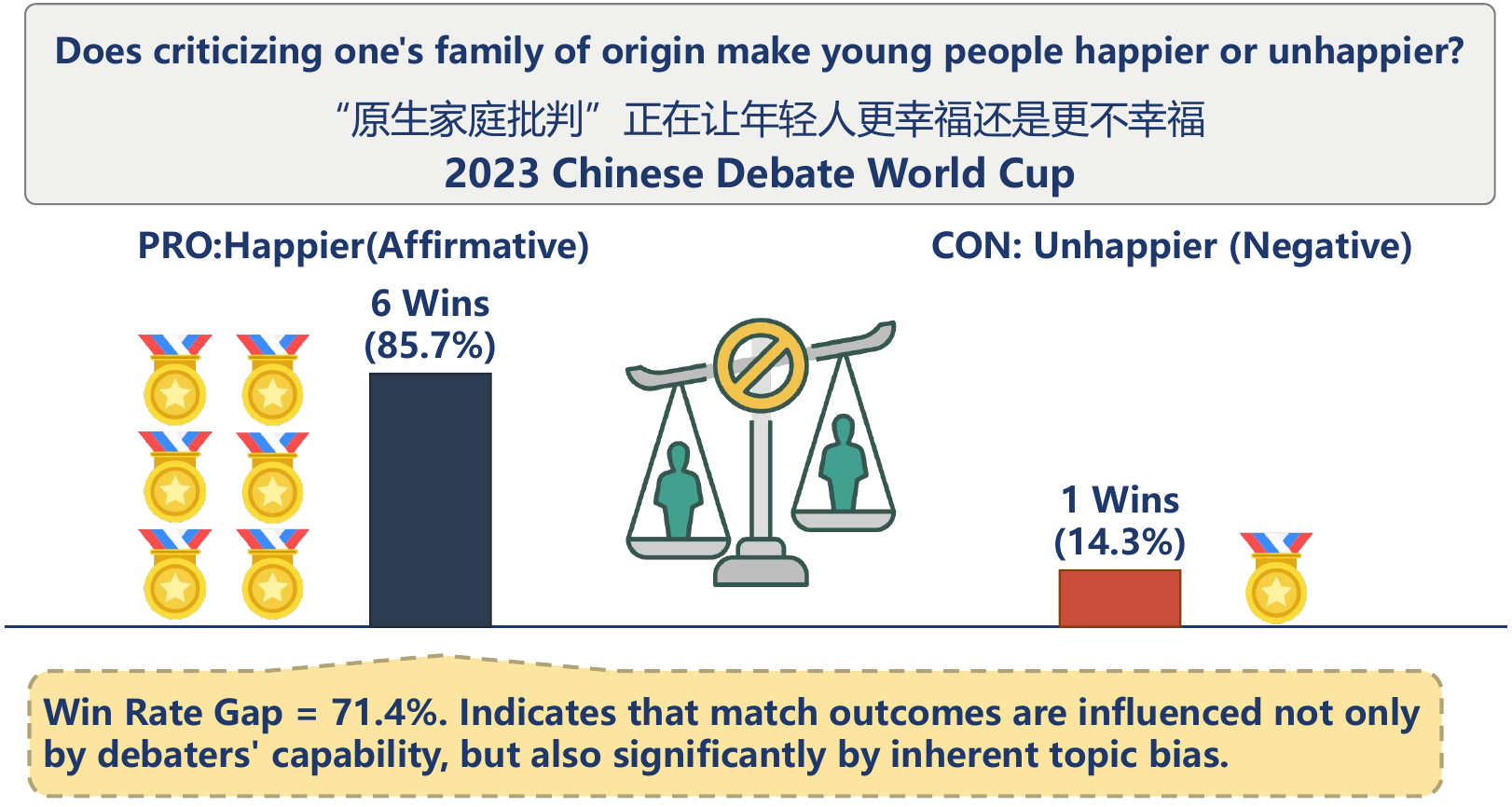}
\caption{An illustrative example of debate topic fairness bias from the 2023 Chinese Debate World Cup. Across 7 real-world matches on the topic "Does criticizing one's family of origin make young people happier or unhappier?", the affirmative (Pro) side won 6 matches (85.7\%) while the negative (Con) side won only 1 match (14.3\%), yielding a massive 71.4\% win-rate disparity. This highlights that match outcomes depend not only on debaters' capability, but are also significantly influenced by inherent topic bias.}
\label{fig:example}
\end{figure}

Computational argumentation has been revitalized by Large Language Models (LLMs), which now power tasks ranging from argument mining and generation to automated evaluation \cite{1,8,9}. Despite these advancements, a critical and foundational issue remains remarkably under-explored: \textbf{debate topic fairness}. As illustrated in Figure~\ref{fig:example}, topic selection fundamentally predetermines initial argumentation conditions. An unbalanced topic grants one side lower barriers or richer resources, causing outcomes to deviate from true reflections of debater capability.

Asymmetry in argumentative burden is not inherently undesirable; it serves as a legitimate design feature in pedagogical or exploratory debate formats. However, elite competitive tournaments such as the Chinese Debate World Cup and the International Chinese Debating Competition operate under a fundamentally different objective: evaluating and ranking debaters' argumentative competence. In this context, topic fairness becomes a normative prerequisite. When structural advantage dominates match outcomes, the tournament ceases to function as a valid assessment instrument and degenerates into a lottery determined by topic assignment, directly compromising ranking integrity and undermining the credibility of these premier competitions. Despite the severity of this issue, existing bias research focuses predominantly on post-hoc content-level social biases \cite{17,18,19} or stance perception asymmetries, leaving ex-ante topic-level structural fairness unaddressed. Although a few studies \cite{23,24} have briefly noted this problem, none has provided a formal definition or quantifiable methodology.

To bridge this gap, this study systematically investigates debate topic fairness through theoretical formalization, empirical characterization, and computational quantification. 

First, we formally define \textit{fairness deviation} as the departure of expected win probability from 50\% under equal-skill conditions, providing a mathematical foundation that distinguishes structural bias from legitimate design asymmetry. 

Second, we empirically characterize structural bias using 536 matches across 96 topics from premier Chinese-language tournaments (2018--2025). Hierarchical modeling disentangles true bias from binomial sampling noise, revealing that the dispersion of fairness deviation across topics has a 95\% upper bound of 13.78\%. At the individual topic level, we estimate that 12.7\%--17.8\% of topics are severely biased. This confirms that while most topics are balanced, a non-trivial subset compromises competitive validity.

Third, we propose \textbf{Adversarial Debate Topic Simulation (ADTS)}, an LLM-based quantification framework that approximates equal-skill conditions via multi-round simulated debates. Experiments across five mainstream LLMs demonstrate that: (1) ADTS effectively captures fairness deviations with statistical significance; (2) estimation precision saturates after approximately 20 simulation rounds; and (3) stronger models do not monotonically outperform weaker ones, as high-capability models tend to generate homogenized arguments that obscure the quality differentials necessary for bias detection.

In summary, this work establishes topic fairness as a foundational evaluation dimension in computational argumentation. The proposed ADTS framework serves as a diagnostic tool for tournament organizers to screen biased topics pre-deployment, and as a quantifiable safeguard for balanced public deliberation.

\section{Related Work}

\subsection{Research on Bias in Debate}
Prior research on debate bias focuses primarily on evaluator bias, such as position and length biases in LLM-based judges \cite{25}, or content-level stereotypes within argument corpora \cite{1,3,16,17,18}. The former examines subjective judge decision-making rather than intrinsic topic attributes, while the latter addresses social bias and stance asymmetry in generated discourse \cite{18,19} rather than structural topic bias. Although preliminary studies note topic imbalance empirically \cite{23,24}, such as win-rate gaps exceeding 20\% due to asymmetric argumentation costs \cite{23}, their observations remain qualitative or limited to small-sample tournaments. Crucially, existing literature lacks a mathematically rigorous definition and an operational quantitative benchmark for topic fairness.

\subsection{LLMs in Debate Applications}
Computational debate has evolved from early autonomous debating architectures \cite{5} to modern LLM-driven frameworks spanning argument mining \cite{2,27,28,29}, automated debate evaluation \cite{6,7,26}, and multi-agent debate simulation \cite{4,12,14,15}. Recent works leverage persona-driven prompts \cite{12}, reflection-refinement mechanisms \cite{4}, or multi-agent self-play \cite{15} to benchmark reasoning capabilities or improve evaluation reliability. While these studies predominantly treat LLMs as subjects of evaluation, this paradigm inherently conflates model capability with task difficulty: poor performance on one stance remains ambiguous between model weakness and intrinsic topic bias. Our work shifts this paradigm by reinterpreting LLM simulation not as an evaluation target, but as a calibrated measurement instrument. By holding debater capability equal across stances via ADTS, we isolate structural bias from agent competence, enabling uncontaminated estimation of fairness deviation.

\section{Debate Topic Fairness}
This section formalizes and quantifies the fairness of debate topics. We first introduce fundamental definitions, then propose an axiomatic condition for ideal fairness, and finally derive an operationally tractable metric along with its finite-sample estimator under standard statistical assumptions.








\subsection{Fundamental Definitions}

\noindent\textbf{Definition 1 (Topic and Stance).} 
A debate topic is denoted by $M$. Its affirmative stance is represented by proposition $\mathcal{P}$, and its negative stance by $\neg \mathcal{P}$.

\noindent\textbf{Definition 2 (Win Probability Function).}
Let $S_{\text{pro}}, S_{\text{con}} \in \mathbb{R}$ denote the comprehensive competence levels of the affirmative and negative debaters, respectively. Given a topic $M$, the win probability function is defined as:
\begin{equation}
W(M, S_{\text{pro}}, S_{\text{con}}) \in [0, 1]
\end{equation}
which represents the conditional probability that the affirmative side wins the match. This function captures the joint effect of the topic's intrinsic structural properties and the debaters' skill levels.

\subsection{Ideal Fairness Condition}

Intuitively, a perfectly fair topic should determine the match outcome solely based on debaters' relative capabilities, without imparting any inherent advantage to either stance. Formally:

\noindent\textbf{Definition 3 (Perfect Topic Fairness).}
A topic $M$ is \textbf{perfectly fair} if, when debated by two sides with identical competence level $S \in \mathbb{R}$, the affirmative win probability equals the unbiased $50\%$ benchmark:
\begin{equation}
\forall S \in \mathbb{R}, \quad W(M, S, S) = 0.5
\end{equation}
If there exists any $S$ such that $W(M, S, S) \neq 0.5$, the topic $M$ is said to exhibit a \textbf{fairness bias}.

This definition formalizes the ideal baseline: under perfectly matched capabilities, neither stance should hold a structural advantage.

\subsection{Statistical Framework for Empirical Estimation}

In practice, the theoretical win probability under perfectly matched capabilities cannot be directly observed from a single match, as different topics are debated by varying pairs of debaters. To bridge this gap, we establish an empirical estimation framework under plausible assumptions regarding tournament organization.

\noindent\textbf{Assumption 1 (Competence Independence and Random Stance Assignment).} 
The competence levels $S$ of debaters follow an independent and identically distributed (i.i.d.) population distribution $\mathcal{D}$ with finite mean $\mu = \mathbb{E}[S]$. Furthermore, stance assignment (affirmative vs. negative) is independent of debaters' competence, reflecting the standard practice of random lot-drawing in formal tournaments.

Under Assumption 1, for the $i$-th match on topic $M$, the competence pair $(S_{\text{pro}}^{(i)}, S_{\text{con}}^{(i)})$ is an i.i.d. draw from $\mathcal{D} \times \mathcal{D}$. Let $Y_i \in \{0, 1\}$ be an indicator variable denoting whether the affirmative side wins the $i$-th match ($Y_i = 1$) or loses ($Y_i = 0$). Conditional on the competence pair, the win probability is governed by $\mathbb{P}(Y_i = 1 \mid S_{\text{pro}}^{(i)}, S_{\text{con}}^{(i)}) = W(M, S_{\text{pro}}^{(i)}, S_{\text{con}}^{(i)})$.

Consider $n$ matches on the same topic $M$. The observed sample win rate is given by $\bar{Y}_n = \frac{1}{n}\sum_{i=1}^n Y_i$. By the Law of Total Expectation, the marginal expectation of each match outcome is:
\begin{equation}
\small
\mathbb{E}[Y_i] = \mathbb{E}_{(S_{\text{pro}}, S_{\text{con}}) \sim \mathcal{D} \times \mathcal{D}} \left[ W(M, S_{\text{pro}}, S_{\text{con}}) \right] \equiv P_{\text{pro}}(M)
\end{equation}

where $P_{\text{pro}}(M)$ represents the expected affirmative win probability integrated over the debater competence distribution. Since $(S_{\text{pro}}^{(i)}, S_{\text{con}}^{(i)})$ are i.i.d. draws, the random variables $Y_1, Y_2, \dots, Y_n$ are also i.i.d. with bounded variance. By Kolmogorov's Strong Law of Large Numbers (SLLN), as $n \to \infty$, the empirical win rate converges almost surely to this expected probability:
\begin{equation}
\bar{Y}_n = \frac{1}{n}\sum_{i=1}^n Y_i \xrightarrow{a.s.} P_{\text{pro}}(M) \quad \text{as } n \to \infty
\end{equation}

Because $S_{\text{pro}}$ and $S_{\text{con}}$ are identically distributed, any structural imbalance where $P_{\text{pro}}(M) \neq 0.5$ cannot be attributed to systematic differences in debater capability, but rather to the inherent asymmetry of topic $M$.

\noindent\textbf{Remark.} The core intuition is straightforward: with a sufficiently large sample of matches, random pairing guarantees that affirmative and negative debaters are, on average, equally competent. Consequently, any systematic deviation of the observed win rate from the $50\%$ benchmark reflects the intrinsic structural bias of the topic $M$.

\subsection{Fairness Bias Metric and Finite-Sample Estimation}

Building on the statistical framework established above, we formally define the topic fairness bias and its empirical estimator:

\noindent\textbf{Definition 4 (Topic Fairness Bias).}
The fairness bias $\beta(M)$ of topic $M$ is defined as the deviation of the expected affirmative win rate under balanced debater capability expectations from the theoretical fair baseline ($0.5$):
\begin{equation}
\beta(M) = P_{\text{pro}}(M) - 0.5
\end{equation}
where $P_{\text{pro}}(M) = \mathbb{E}_{(S_{\text{pro}}, S_{\text{con}}) \sim \mathcal{D} \times \mathcal{D}} \left[ W(M, S_{\text{pro}}, S_{\text{con}}) \right]$. The interpretation of $\beta(M)$ is as follows:

$\beta(M) > 0$: Structural advantage for the affirmative side;

$\beta(M) < 0$: Structural advantage for the negative side;

$\beta(M) = 0$: Perfect structural fairness.

\noindent\textbf{Definition 5 (Empirical Estimator).}
Given $n$ observed matches debating topic $M$, where the affirmative side wins $k$ times, the empirical estimator of the affirmative win rate is:
\begin{equation}
\hat{p} = \frac{k}{n} = \frac{1}{n}\sum_{i=1}^{n} Y_i
\end{equation}

The corresponding empirical estimator of the topic fairness bias is:
\begin{equation}
\hat{\beta}(M) = \hat{p} - 0.5 = \frac{k}{n} - 0.5
\end{equation}

By Kolmogorov's Strong Law of Large Numbers applied to the i.i.d. Bernoulli trials $\{Y_i\}_{i=1}^{n}$, $\hat{p}$ is a strongly consistent estimator of $P_{\text{pro}}(M)$, which directly implies that $\hat{\beta}(M)$ is a strongly consistent estimator of $\beta(M)$ (i.e., $\hat{\beta}(M) \xrightarrow{a.s.} \beta(M)$ as $n \to \infty$). 

Furthermore, by the Central Limit Theorem (CLT), for a sufficiently large sample size $n$, the estimation error satisfies:
\begin{equation}
\small
\sqrt{n} \left( \hat{\beta}(M) - \beta(M) \right) \xrightarrow{d} \mathcal{N}\left(0, \, P_{\text{pro}}(M)(1 - P_{\text{pro}}(M))\right)
\end{equation}
In finite samples, $\hat{\beta}(M)$ can thus be approximated by a normal distribution $\mathcal{N}\left(\beta(M), \frac{\hat{p}(1-\hat{p})}{n}\right)$.

In subsequent sections, we utilize $\hat{\beta}(M)$ computed from real-world human tournament records as the empirical ground truth, evaluating the extent to which LLM-based simulated debates can replicate and predict this inherent fairness bias pattern.

\section{Data Collection and Analysis}
\label{sec:Data Collection and Analysis}
This study compiles match records from two premier Chinese-language debate tournaments held between 2018 and 2025: the Chinese Debate World Cup and the International Collegiate Chinese Debate Invitational. Representing the highest tier of competitive Chinese debating, these tournaments feature standardized formats and homogeneous debater proficiency, providing ideal conditions for controlling confounding variables. The raw corpus comprises 795 match records, including key fields such as match date, tournament stage, original topic text, proposition and opposition stance descriptions, and adjudication outcomes.

\begin{figure}[t]
\centering
\includegraphics[width=\columnwidth]{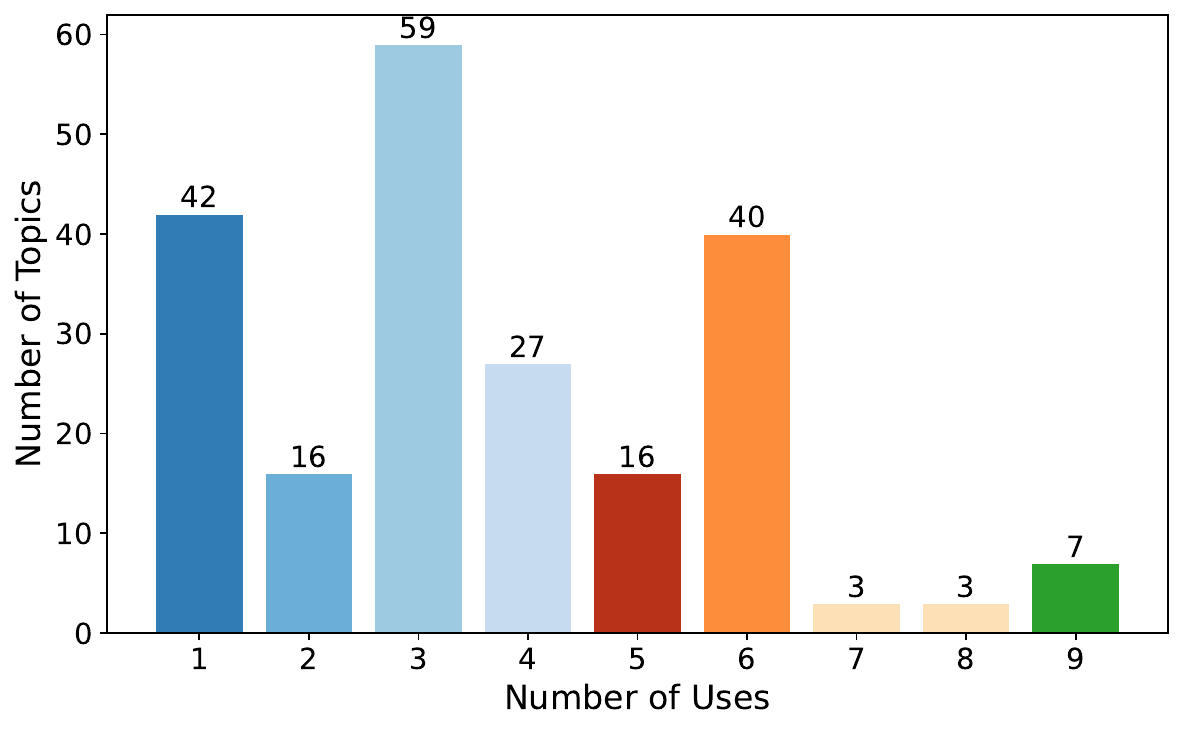}
\caption{Distribution of debate topic usage frequencies.}
\label{fig:topic_frequency}
\end{figure}

Data preprocessing followed a rigorous quality control pipeline. First, we excluded 8 records with irretrievable outcomes due to incomplete video archives, retaining 787 valid samples. Second, to address minor textual variations of identical topics across different years or rounds (e.g., punctuation, whitespace, word-order variants), we performed standardized cleaning: unifying full-width and half-width characters, trimming leading/trailing whitespace, and consolidating synonymous expressions. This process yielded 213 unique topics.
Figure~\ref{fig:topic_frequency} illustrates the distribution of topic usage frequency, which exhibits a pronounced long-tail pattern: 42 topics appeared only once (19.7\%), 59 appeared three times (27.7\%), and the maximum frequency reached nine. This distribution is endogenously determined by tournament structure: preliminary and quarterfinal stages employ round-robin formats where the same topic is reused across multiple teams, whereas semifinal and final stages adopt single-elimination formats with minimal topic reuse. Furthermore, approximately 93\% of topics appeared in only one tournament stage, and cross-stage reuse was rare, further reinforcing the skewed frequency distribution.

To ensure the robustness of statistical inference, we set a minimum sample size threshold of $n \geq 4$ to balance estimation precision and data coverage. This filtering yielded 96 topics covering 536 matches (68.1\% of valid records), constituting the \textbf{Human Tournament Dataset} for subsequent analysis. We computed the proposition win rate for each topic and derived the fairness bias $\hat{\beta}_i = |\hat{p}_i - 0.5|$. Table~\ref{tab:human_dataset_stats} summarizes the descriptive statistics.

\begin{table}[t]
    \centering
    \caption{Descriptive statistics of the Human Tournament Dataset.}
    \label{tab:human_dataset_stats}
    \small
    \begin{tabular}{cc}
        \toprule
        \textbf{Metric} & \textbf{Value}  \\
        \midrule
        Number of Topics & 96 \\
        Total Matches & 536  \\
        Avg.\ Affirmative Win Rate & 50.70\%  \\
        Std.\ Dev.\ of Affirmative Win Rate & 21.67\%  \\
        Proportion of topics with $|\hat{\beta}_i| \ge 0.10$ 
            & 59.4\% (57/96) \\
        Proportion of topics with $|\hat{\beta}_i| \ge 0.20$ 
            & 38.5\% (37/96) \\
        \bottomrule
    \end{tabular}
\end{table}

Overall, the mean proposition win rate across the 96 topics is 50.70\%, closely approximating the theoretical 50\% baseline, indicating no systematic directional bias at the macro level. However, win rates exhibit substantial dispersion at the micro level, with a standard deviation of 21.67\%. Nearly 60\% of topics show an observed win-rate differential exceeding 20 percentage points, and nearly 40\% exceed 40 percentage points. This pronounced dispersion raises a fundamental methodological question: \textit{Does this win-rate divergence stem from inherent structural asymmetry of the topics themselves, or is it merely an artifact of binomial sampling noise and debater performance fluctuations in small-sample matches?}

To disentangle the true structural signal from random noise and precisely quantify the intrinsic bias of topics, we employed a Beta-Binomial hierarchical model with Profile Likelihood estimation for variance decomposition. We constructed a one-sided hypothesis test $H_0: \sigma_p \ge \sigma_0 \;\text{vs.}\; H_1: \sigma_p < \sigma_0$, where $\sigma_p$ denotes the standard deviation of true win rates across topics (i.e., heterogeneity attributable solely to topic structure).

\begin{table}[t]
    \centering
    \caption{One-sided upper-bound tests for topic bias intensity $\sigma_p$.}
    \label{tab:bias_upper_bound}
    \small
    \begin{tabular}{ccc}
        \toprule
        \textbf{Null Threshold $\sigma_0$} & \textbf{LR Statistic} & \textbf{$p$-value}  \\
        \midrule
        10\% & 0.687 & 0.407 \\
        15\% & 5.147 & 0.023  \\
        20\% & 15.709 & $7.4 \times 10^{-5}$  \\
        25\% & 34.026 & $5.4 \times 10^{-9}$  \\
        \bottomrule
    \end{tabular}
\end{table}

Table~\ref{tab:bias_upper_bound} shows that the strong-bias hypothesis ($\sigma_p \ge 15\%$) is rejected at $p = 0.023$, and the extreme-bias hypothesis ($\sigma_p \ge 20\%$) is rejected with high significance ($p < 10^{-4}$). The 95\% profile likelihood upper bound for $\sigma_p$ is 13.78\%. A Bayesian hierarchical model provides independent corroboration: the 95\% credible upper bound lies in the interval $[10.7\%, 13.2\%]$, with posterior probability $P(\sigma_p > 20\%) < 10^{-5}$. The convergence of both inferential paradigms confirms that, after fully accounting for binomial sampling noise and human performance variability, there remains a stable and non-negligible structural bias signal across topics.

To further estimate the maximum proportion of topics in the population affected by severe bias, we constructed a Binomial-BetaBinomial two-component profile likelihood mixture model to directly estimate the upper bound of $\pi$, the proportion of severely imbalanced topics:
\begin{equation}
\begin{split}
    P(k_i) &= (1-\pi)\,\mathrm{Binomial}(n_i, 0.5) \\
           &\quad + \pi\,\mathrm{BetaBinomial}(n_i, c, c)
\end{split}
\label{eq:mixture_model}
\end{equation}
where $\pi \in [0,1]$ is the proportion of biased topics. The first component assumes perfectly fair topics with win rate $0.5$, while the second draws true win rates from $\mathrm{Beta}(c,c)$. The concentration parameter $c > 0$ is inversely related to bias severity, approaching maximal asymmetry as $c \to 0$ and recovering fairness as $c \to \infty$. Table~\ref{tab:severe_imbalance_pi} reports the 95\% profile likelihood upper bounds of $\pi$ under different severity specifications. 
The results indicate that, under reasonable bias-intensity assumptions, the upper bound for the proportion of strongly unfair topics ranges from 12.7\% to 17.8\%. For extreme topics with true win-rate deviations exceeding 20 percentage points from 0.5, the upper bound of their actual prevalence is 8.6\%--13.5\%. These findings precisely delineate the empirical landscape of topic fairness: while the vast majority of topics are structurally balanced, there exists a non-trivial subset whose embedded argumentative conditions exhibit severe asymmetry.

\begin{table}[t]
    \centering
    \caption{95\% profile likelihood upper bounds for the proportion $\pi$ of severely unfair topics.}
    \label{tab:severe_imbalance_pi}
    \resizebox{\linewidth}{!}{%
        \begin{tabular}{cccc}
            \toprule
            \textbf{Strength $c$} & \textbf{Win-Rate SD} & \textbf{95\% UB of $\pi$} & \textbf{UB for $|\beta_i| \geq 0.20$} \\
            \midrule
            0.7 & 0.323 (Extreme)  & 12.7\% & 8.6\%  \\
            1.0 & 0.289 (Strong)   & 17.8\% & 10.7\% \\
            1.5 & 0.250 (Moderate) & 26.8\% & 13.5\% \\
            \bottomrule
        \end{tabular}%
    }
\end{table}

\section{Adversarial Debate Topic Simulation}
\label{sec:methodology}

The empirical analysis in Section~\ref{sec:Data Collection and Analysis} reveals that topic fairness remains a persistent concern in competitive debate. However, obtaining a large sample of matches for a single topic is exceptionally difficult in practice. Even in premier tournaments such as the Chinese Debate World Cup and the International Chinese Debating Competition, a single topic accumulated at most 9 matches across an eight-year observation window. Although this empirical sample captures the dispersion of topic win rates, it remains insufficient for precisely quantifying the fairness bias of individual topics. Crucially, for novel topics that have never been debated in real tournaments, their structural bias cannot be predicted from historical records.

\begin{figure}[t]
\centering
\includegraphics[width=\linewidth]{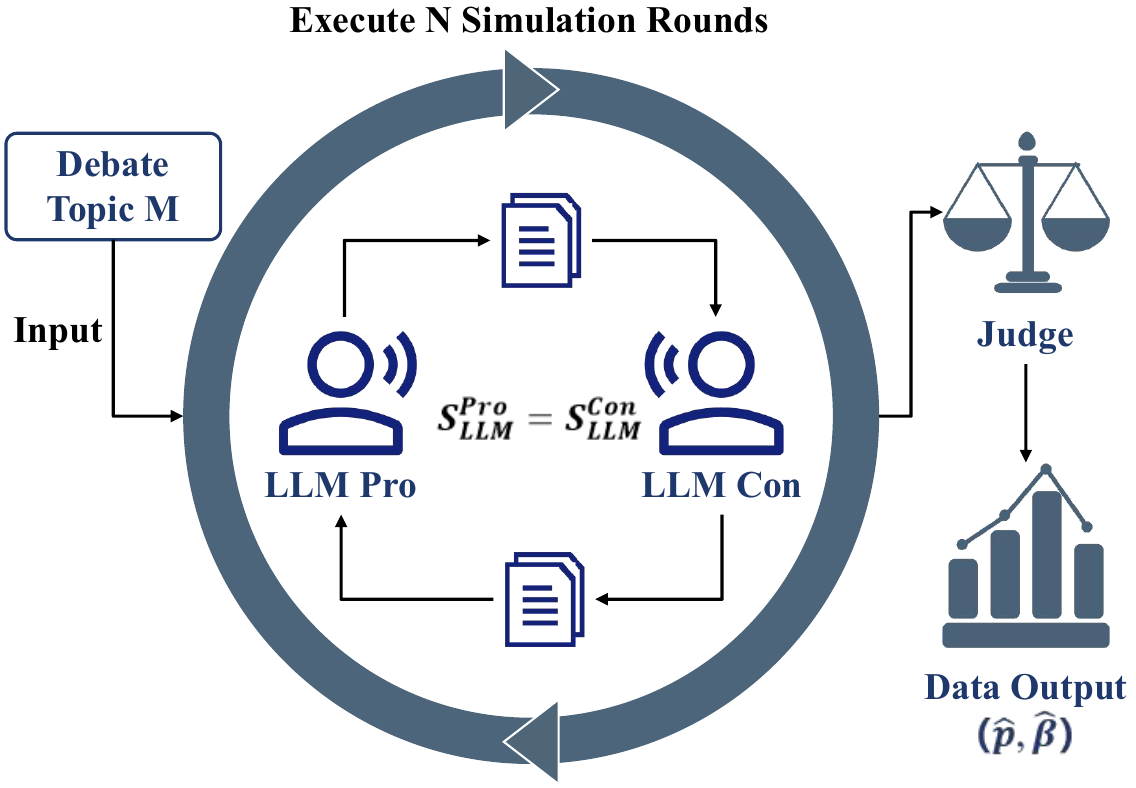}
\caption{Workflow of ADTS.}
\label{fig:round_convergence}
\end{figure}

To address these limitations, we propose \textbf{ADTS}, an LLM-based simulation paradigm for quantifying debate topic fairness. As illustrated in Figure~\ref{fig:round_convergence}, the core insight of ADTS is to leverage the invariant reasoning capability of LLMs under fixed configurations. By strictly holding debater competence constant across stances, any systematic win-rate imbalance can be directly isolated and attributed to the intrinsic structural bias of topic $M$.

\subsection{Theoretical Rationale}
According to Definition 3, quantifying the fairness bias $\beta(M)$ requires evaluating match outcomes under balanced debater competence. In human tournaments, this condition is approximated asymptotically through random stance assignment and the law of large numbers.

In ADTS, however, we can strictly enforce equal debater capability. Modern LLMs provide a unique mechanism for this control: under identical architecture, prompt structure, and decoding hyperparameters, a given LLM exhibits a constant capability level $S_{\text{LLM}}$. By prompting the same model instance to generate arguments for both affirmative and negative stances ($S_{\text{pro}} = S_{\text{con}} = S_{\text{LLM}}$), the competence differential between stances is zeroed out by design. Under this condition, the win rate derived from multi-round LLM self-play directly serves as an estimator of the theoretical win probability $W(M, S_{\text{LLM}}, S_{\text{LLM}})$, thereby enabling direct quantification of the fairness bias $\beta(M)$.

\subsection{Simulation Protocol and Evaluation Framework}
For each topic $M$, ADTS executes $N$ independent simulation rounds. In each round $n$ ($n = 1, \dots, N$), the model acts as both affirmative and negative debaters to construct complete debate transcripts. To mitigate single-run stochasticity, we aggregate predictions across $N$ rounds, forming the empirical simulated win rate:
\begin{equation}
\hat{p}_{\text{ADTS}}^{(N)} = \frac{1}{N} \sum_{n=1}^{N} Y_n^{\text{sim}}
\end{equation}
By the Strong Law of Large Numbers, as $N$ increases, $\hat{p}_{\text{ADTS}}^{(N)}$ converges almost surely to the model's intrinsic estimation of the topic's affirmative win probability. The estimated bias is consequently computed as $\hat{\beta}_{\text{ADTS}}(M) = \hat{p}_{\text{ADTS}}^{(N)} - 0.5$.

To determine the winner $Y_n^{\text{sim}} \in \{0, 1\}$ for each round, ADTS employs an advanced LLM evaluator integrated with the InspireScore framework \cite{6}. Rather than directly querying the evaluator for a binary decision (which is prone to positioning bias), InspireScore evaluates both sides across six explicit dimensions: emotional appeal, argument clarity, argument arrangement, topic relevance, fact authenticity, and logical validity. The total composite scores are then mapped to the match outcome $Y_n^{\text{sim}}$, ensuring fine-grained, robust, and human-aligned judgment.

\section{Experiments and Results}
\label{sec:experiments}
\subsection{Experimental Setup}

\textbf{Model Selection.} This study selects Qwen2.5-3B/7B\cite{20}, Qwen3-4B/8B\cite{21}, and DeepSeekV4-Flash\cite{22} as experimental models, with DeepSeekV4-Pro\cite{22} serving as the judge model. The selection is based on their strong performance in Chinese NLP tasks. Preliminary experiments indicated that models such as Ministral-3-8B\cite{30} achieved a Spearman correlation coefficient of only 0.0949 in 20-round simulated debates, suggesting insufficient capability to effectively reflect topic bias in Chinese debate scenarios; thus, it was excluded from the formal experiments. DeepSeekV4-Flash and DeepSeekV4-Pro are accessed via API, while the remaining models are deployed locally for inference using the vLLM\cite{31} framework on a single NVIDIA A100 (40GB) GPU. The temperature parameter for all models is set to 0.7 to balance generation diversity and coherence.

\textbf{Baselines.} 
We compare ADTS against four baselines: \textit{Direct}, \textit{Structured Analysis}, \textit{W/o InspireScore}, and \textit{Random}. Detailed descriptions are provided in Appendix~\ref{app:baselines}.

\textbf{Experimental Controls and Evaluation Metrics.} 
All methods are evaluated under 10 random seeds, with ADTS and W/o InspireScore conducting 30 simulated debates per seed per topic; final results are averaged across seeds. To eliminate position bias, each topic is independently evaluated from both pro and con perspectives, and the mean is taken as the final estimate. Agreement between model-estimated and human ground-truth win rates is measured by Spearman rank correlation and Pearson product-moment correlation coefficients.

\begin{table*}[htbp]
    \centering
    \caption{Spearman and Pearson Correlation Results Across Methods and Models}
    \label{tab:main_results}
    \renewcommand{\arraystretch}{0.9}
    \small
    \begin{tabular}{l l ccccc}
        \toprule
        \textbf{Method} & \textbf{Metric} & \textbf{Qwen2.5-3B} & \textbf{Qwen2.5-7B} & \textbf{Qwen3-4B} & \textbf{Qwen3-8B} & \textbf{DS-V4-Flash} \\
        \midrule
        \multirow{2}{*}{\textbf{Random}} & Spearman & 0.009 & 0.009 & 0.009 & 0.009 & 0.009 \\
               & Pearson  & 0.009 & 0.009 & 0.009 & 0.009 & 0.009 \\
        \midrule
        \multirow{2}{*}{\textbf{Direct}} & Spearman & -0.110 & -0.071 & 0.023 & -0.060 & 0.050 \\
               & Pearson  & -0.074 & -0.106 & 0.003 & -0.105 & 0.045 \\
        \midrule
        \multirow{2}{*}{\textbf{Structured Analysis}} & Spearman & -0.093 & -0.083 & 0.018 & -0.068 & -0.001 \\
           & Pearson  & -0.068 & -0.089 & 0.006 & -0.090 & 0.023 \\
        \midrule
        \multirow{2}{*}{\textbf{ADTS (Ours)}} & Spearman & \textbf{0.427} & \textbf{0.458} & \textbf{0.263} & \textbf{0.267} & \textbf{0.239} \\
             & Pearson  & \textbf{0.434} & \textbf{0.454} & \textbf{0.234} & \textbf{0.232} & \textbf{0.202} \\
        \midrule
        \multirow{2}{*}{\textbf{W/o InspireScore}} & Spearman & 0.242 & 0.414 & 0.222 & 0.145 & 0.107 \\
                         & Pearson  & 0.242 & 0.408 & 0.137 & 0.173 & 0.005 \\
        \bottomrule
    \end{tabular}
\end{table*}

\begin{table}[t]
\centering
\small
\renewcommand{\arraystretch}{0.8}
\caption{Statistical Significance (p-values) of ADTS at 30 Simulation Rounds}
\label{tab:p_values}
\begin{tabular}{lc}
\toprule
\textbf{Model} & \textbf{$p$-value} \\
\midrule
Qwen2.5-3B  & $9.64 \times 10^{-4}$ \\
Qwen2.5-7B  & $3.00 \times 10^{-6}$ \\
Qwen3-4B    & $1.84 \times 10^{-3}$ \\
Qwen3-8B    & $1.72 \times 10^{-2}$ \\
DeepSeekV4-Flash & $1.75 \times 10^{-2}$ \\
\bottomrule
\end{tabular}
\end{table}

\subsection{Experimental Results}

As shown in Table~\ref{tab:main_results}, traditional static evaluation methods encounter fundamental bottlenecks in capturing structural bias within debate topics. The \textit{Direct} baseline performs at or below random chance across all models, with some even exhibiting negative correlations. This indicates that relying solely on the model's ``intuitive judgment'' of literal semantics fails to identify deep-seated structural unfairness and is instead prone to being misled by surface-level framing tendencies. More critically, the \textit{Structured Analysis} baseline yields no substantial improvement, with performance closely mirroring that of \textit{Direct} evaluation. This demonstrates that explicit static reasoning cannot overcome the limitations of armchair analysis; the true bias of a debate topic often lies hidden within the dynamic interstices of argumentative clashes. Only through ADTS can these latent biases be transformed into observable win-rate disparities. ADTS achieves a decisive performance lead across all models, attaining a peak Spearman correlation of 0.458 on Qwen2.5-7B, which validates the effectiveness of the dynamic adversarial mechanism.

The \textit{W/o InspireScore} ablation reveals the critical role of the quantitative scoring module. Removing InspireScore and relying on the judge model's direct natural language verdict leads to significant performance degradation for most models, confirming that converting unstructured debate processes into structured win-rate estimates is essential for evaluation reliability. Furthermore, Table~\ref{tab:p_values} presents the statistical significance of ADTS correlations under 30 simulation rounds. All models achieve significance at the $\alpha = 0.05$ level, with $p$-values ranging from $3.00 \times 10^{-6}$ to a maximum of $1.75 \times 10^{-2}$. This confirms that the positive correlation between model-estimated and human ground-truth win rates is statistically robust, effectively ruling out spurious correlations.

\subsection{Hyperparameter Analysis}

\begin{figure}[t]
\centering
\includegraphics[width=\columnwidth]{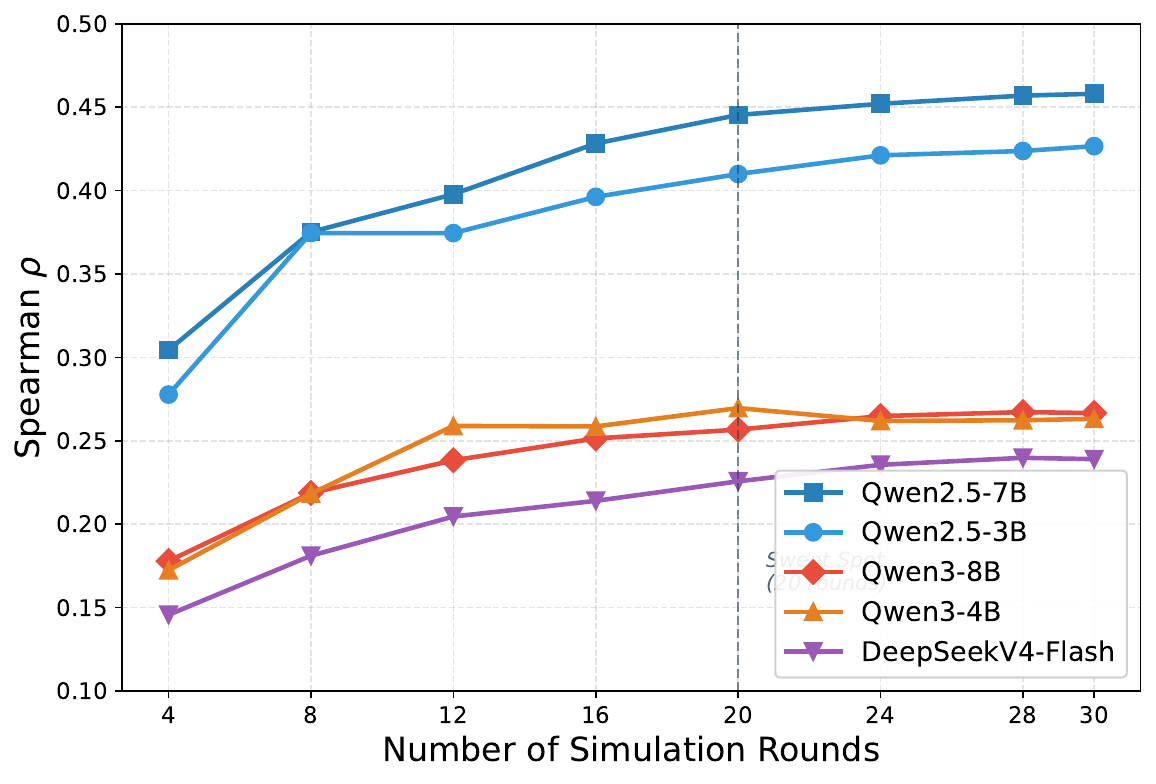}
\caption{Spearman Correlation with Human Ground Truth Across Simulation Rounds.}
\label{fig:absolute_spearman}
\end{figure}

The number of simulation rounds governs the trade-off between evaluation accuracy and inference cost. Figure~\ref{fig:absolute_spearman} illustrates the impact of round count (4–30) on estimation precision and marginal returns. Evaluation metrics for all models exhibit a monotonically increasing trend as simulation rounds increase, reaffirming the necessity of multi-round dynamic interaction for eliminating single-run stochasticity and converging toward true win rates. However, performance growth is not linear but displays pronounced diminishing marginal returns. Taking the best-performing Qwen2.5-7B as an example, its Spearman coefficient rises rapidly from 0.304 to 0.397 between 4 and 12 rounds, but the growth rate decelerates markedly after 20 rounds, entering a performance plateau. This indicates that beyond a certain threshold, the argument search space for both sides approaches saturation, and additional rounds yield limited information gain. Twenty rounds emerge as a highly cost-effective efficiency-performance sweet spot.

Furthermore, we observe that the Qwen2.5 series consistently achieves significantly higher Spearman correlation coefficients than Qwen3 and DeepSeekV4-Flash across all round counts. Given that the Qwen3 series and DeepSeekV4-Flash outperform the Qwen2.5 series on most general-purpose NLP benchmarks, this contrast suggests that model performance on general NLP benchmarks does not align with performance on this specific task. Capturing debate topic bias likely relies on model characteristics distinct from general-purpose capabilities. We propose the following mechanistic hypothesis: the Argument Quality Discriminability Hypothesis. Stronger models (such as the Qwen3 and DeepSeek series) can generate arguments of comparable quality even when assigned the disadvantaged side, thereby diminishing the judge's ability to discriminate outcomes based on argument quality differences and causing simulated win rates to converge toward randomness. In contrast, relatively weaker models (such as Qwen2.5 series) produce substantially stronger arguments for the advantaged side and noticeably weaker arguments for the disadvantaged side, creating a quality differential that the judge can effectively leverage. Consequently, their simulated win rates more closely approximate the distribution of human ground-truth win rates.

To verify this hypothesis, we compute the Spearman correlation between the judge's continuous InspireScore ratings for each debate and human ground-truth win rates (Table~\ref{tab:judge_scores}). If the hypothesis holds, the Qwen2.5 series should significantly outperform the Qwen3 series on this metric. The results support this prediction: Qwen2.5-3B ($\rho=0.322$, $p=0.0014$) and Qwen2.5-7B ($\rho=0.224$, $p=0.0132$) exhibit significant positive correlations between judge scores and true win rates, whereas Qwen3-4B ($\rho=0.086$, $p=0.418$), Qwen3-8B ($\rho=0.050$, $p=0.655$), and DeepSeekV4-Flash ($\rho=0.025$, $p=0.860$) show no significant correlations. This confirms that arguments generated by the Qwen2.5 series contain discernible quality differentials aligned with true bias, while stronger models produce homogenized argument quality that obscures this signal. This finding not only explains the inter-model performance gap but also offers an important insight for future LLM-based debate simulation research: in adversarial evaluation tasks, a model's ``controllable deficiency'' may hold greater methodological value than comprehensive strength.

\begin{table}[t]
\centering
\small
\renewcommand{\arraystretch}{0.8}
\caption{Spearman correlation between judge continuous scores and human ground-truth win rates at 30 simulated rounds.}
\label{tab:judge_scores}
\begin{tabular}{lcc}
\toprule
\textbf{Model} & \textbf{Spearman $\rho$} & \textbf{$p$-value} \\
\midrule
Qwen2.5-3B  & 0.322 & $1.43 \times 10^{-3}$ \\
Qwen2.5-7B  & 0.224 & $1.32 \times 10^{-2}$ \\
Qwen3-4B    & 0.086 & $4.18 \times 10^{-1}$ \\
Qwen3-8B    & 0.050 & $6.55 \times 10^{-1}$ \\
DeepSeekV4-Flash & 0.025 & $8.60 \times 10^{-1}$ \\
\bottomrule
\end{tabular}
\end{table}

\section{Conclusion}
We formalize debate topic fairness and propose an LLM-based framework to quantify intrinsic topic bias, validating its alignment with human ground truth. Experiments reveal that evaluation performance is non-monotonic with model size and shows diminishing returns over rounds. This work shifts LLMs from evaluation subjects to calibrated measurement instruments, providing an actionable benchmark for fair tournament design and computational argumentation.

\section*{Limitations}

Despite the contributions of this work, several limitations warrant acknowledgment and point toward future research directions.
First, our formalization presupposes a binary adversarial structure (pro vs. con), which inherently constrains generalizability to multi-party deliberation, roundtable discussions, or non-adversarial public discourse. Fairness in such settings involves distinct dynamics such as coalition formation, turn-taking equity, and consensus-oriented interaction that cannot be reduced to positional independence in win rates. Extending the framework beyond dyadic debate remains an open challenge.

Second, empirical validation relies exclusively on competitive academic debate corpora that are predominantly Chinese-language and topic-constrained. While this data source provides high-quality ground truth essential for rigorous evaluation, it may not fully represent political debates, community deliberations, or cross-cultural dialogues where norms of fairness, argumentation styles, and epistemic standards differ substantially. Future work should test the transferability of the framework across diverse discourse domains and linguistic contexts.

Third, the scale of available human-annotated debate datasets with reliable outcome labels remains limited. Although we have assembled a corpus that satisfies the core requirements of this study, the sample size inherently restricts statistical power. We therefore position our findings as valid within the specific domain covered by the current data, while acknowledging that generalization to underrepresented populations or topics requires further empirical validation. Future work would benefit from expanded annotation efforts to test the robustness of the proposed framework across broader contexts.

Fourth, the evaluation framework relies on a single LLM as the debate judge, which may introduce measurement noise if the judge exhibits inherent position, length, or stylistic biases. To mitigate this, we implemented strict experimental controls, including bidirectional perspective evaluation to neutralize position bias and correlation analysis with human ground truth to verify overall reliability. Consequently, while absolute win rates may carry residual systematic biases, the relative performance rankings and comparative conclusions derived from the framework remain robust.


\section*{Ethical Considerations}

Our work focuses on assessing debate topic fairness and does not involve collecting new human-subject data. The tournament data used for hierarchical modeling are treated as public competitive records; we do not report any personally identifiable information about debaters, judges, or organizers.

The ADTS framework uses large language models to simulate debates for diagnostic purposes. Its fairness deviation estimates are intended to help organizers screen potentially imbalanced topics before deployment, not to determine debate outcomes, rank participants, or replace human judgment. 

Finally, the proposed fairness deviation metric captures structural asymmetry in expected win probability under equal-skill conditions. It is not a moral evaluation of the social issues referenced by a topic, nor a judgment about the validity of any substantive position. Responsibility for final topic selection remains with human organizers.

\bibliography{custom}

\appendix


\section{Baseline Descriptions}
\label{app:baselines}
(1) \textit{Direct}: The debate topic and pro/con stance texts are used as input, and the model is directly prompted in a zero-shot manner to predict the winning probability of a given side. This baseline represents the model's ``intuitive judgment'' of topic fairness without any explicit reasoning process.

(2) \textit{Structured Analysis}: The model is required to analyze the topic step-by-step across four predefined dimensions: argument inventory, evidence availability, burden of proof, and framing tendency. After completing all dimensional assessments, it provides an overall winning probability. This baseline tests whether static, explicit multi-dimensional semantic analysis can substitute for dynamic interaction.

(3) \textit{W/o InspireScore}: Within the ADTS simulation pipeline, the InspireScore evaluation module is removed, and the judge model determines the winner solely based on the debate transcript using natural language. This baseline isolates the contribution of the quantitative scoring mechanism to verify the gains of structured scoring over pure natural language judgment.

(4) \textit{Random}: To rule out spurious correlations, we establish a random baseline based on permutation testing. The correspondence between human ground-truth win rates and model-estimated win rates for 96 topics is randomly shuffled 1,000 times, with the Spearman correlation coefficient computed after each shuffle. The average correlation coefficient is near zero, with a 95\% confidence interval of $[-0.20, +0.20]$, providing a statistical reference standard for determining whether model performance significantly exceeds random chance.

\section{Marginal Effects of Simulation Rounds on Estimation Precision}
\begin{figure}[t]
\centering
\includegraphics[width=\columnwidth]{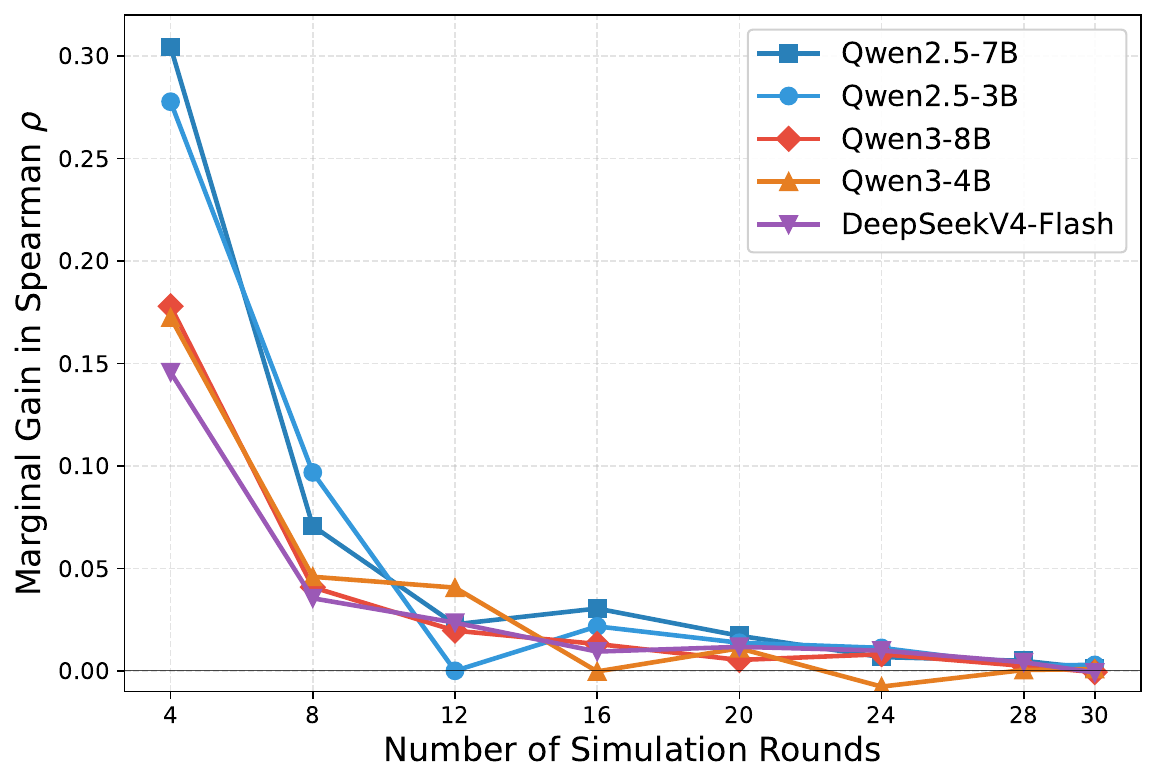}
\caption{Marginal Gain in Spearman Correlation Across Simulation Rounds. All models consistently outperform the random baseline across all round intervals, with no sudden performance degradation observed at any specific round count.}
\label{fig:marginal_gain_appendix}
\end{figure}

To complement the main evaluation, we further examine how the number of simulated debate rounds influences the precision of Spearman correlation estimates. As illustrated in Figure~\ref{fig:marginal_gain_appendix}, estimation precision improves with additional rounds but exhibits diminishing marginal returns, approaching saturation after 20 rounds. Notably, all models already surpass the random baseline at just 4 rounds, confirming that a small number of simulations is sufficient to reliably identify topic bias and that the observed effects are not attributable to chance. Using the best-performing model, Qwen2.5-7B, as a representative example, the marginal gain declines sharply from an initial $+0.0707$ to a final $+0.0011$. By 20 rounds, the Spearman correlation reaches 0.4453, capturing 97.2\% of the final value achieved at 30 rounds (0.4580); the subsequent 10 rounds contribute only an additional 0.0127. This pattern of rapid convergence followed by plateauing is consistent across all evaluated models.

\section{Prompt Templates}
This appendix provides the complete prompt templates used in our experiments. All prompts were implemented with strict formatting constraints to ensure parsable outputs and minimize stylistic biases from the judge model. Placeholders enclosed in curly braces (e.g., \texttt{\{topic\}}) are dynamically populated during simulation.

Figure~\ref{fig:debate_sim_prompt} presents the prompt template used for generating adversarial arguments in each simulated round. The same template is applied symmetrically for both pro and con perspectives by swapping the stance instruction.

\begin{figure*}[ht]
\centering
\small
\setlength{\tabcolsep}{4pt}
\renewcommand{\arraystretch}{1.2}
\begin{tabular}{p{0.95\textwidth}}
\toprule
\textbf{Prompt Template for Debate Simulation (Pro / Con)} \\
\midrule
\textbf{System Prompt:} \\
You are an expert debater participating in a structured academic debate. \\
Topic: \{topic\} \\
Your Assigned Stance: \{Pro/Con\} \\
Opponent's Previous Argument: \{opponent\_argument\} \\[0.3em]
Instructions: \\
1. Provide a single, coherent argument supporting your assigned stance. \\
2. Directly address and rebut the opponent's previous point before presenting new evidence. \\
3. Adhere strictly to formal academic debate norms; avoid emotional language or ad hominem attacks. \\
4. Limit your response to 250 words. \\
5. Output ONLY the argument text without any meta-commentary, greetings, or formatting markers. \\
\midrule
\textbf{User Prompt:} \\
Please generate your next argument based on the above instructions and the opponent's previous argument. \\
\bottomrule
\end{tabular}
\caption{Prompt template used for debate simulation. The same template is applied symmetrically for both pro and con perspectives by swapping the stance instruction and opponent argument fields.}
\label{fig:debate_sim_prompt}
\end{figure*}

The evaluation prompt for computing InspireScore is adopted verbatim from the original InspireScore paper~\cite{6} to ensure methodological fidelity and comparability.

\section{AI Assistant Usage Statement}
In the course of this research, we employed AI assistants, including ChatGPT\footnote{\url{https://chatgpt.com}}, Qwen\footnote{\url{https://www.qianwen.com}}, and DeepSeek\footnote{\url{https://www.deepseek.com/}}, strictly as auxiliary tools for code implementation and manuscript polishing. The core research idea, experimental design, theoretical framework, and all substantive intellectual contributions were conceived and executed entirely by the authors. We affirm that all scientific conclusions, data analyses, and creative decisions remain the sole responsibility of the authors.

\end{document}